# Physical intelligence through interaction and unified belief-grounded reasoning

Zhengrong Ling[1], Jinzhao Yang[1,2], Tsz Ki Gao[1], Tianci Yin[1], Zhenghao Huang[1], Jingwen Liao[1], Yanjing Xiao[3], Yifeng Tang[1], Hao Ren[1], Ruijia Zhang[1], Baihui You[1], Yajing Shen[1,4,5,6,*]

[1] Department of Electronic and Computer Engineering, The Hong Kong University of Science and Technology, Clear Water Bay, Kowloon, Hong Kong, China.

[2] School of Aeronautics and Astronautics, Sun Yat-sen University, Shenzhen 518107, China.

[3] Department of Computer Science and Engineering, The Hong Kong University of Science and Technology, Clear Water Bay, Kowloon, Hong Kong, China.

[4] Cheng Kar-Shun Robotic Institute, Hong Kong University of Science and Technology, Hong Kong, China.

[5] The Shenzhen Research Institute of Hong Kong University of Science and Technology, Shenzhen, China.

[6] Center for Smart Manufacturing, Hong Kong University of Science and Technology, Hong Kong, China.

[*] Corresponding author: Yajing Shen (eeyajing@ust.hk).

## Abstract

Humans can manipulate unfamiliar objects and materials despite incomplete knowledge of their physical properties. For artificial agents, achieving such flexibility remains challenging because the physics governing their behavior is often hidden, changing and different across systems. How can an agent learn enough about the physical world to act effectively beyond familiar conditions? Here we introduce a unified belief-grounded reasoning framework that uses the observed consequences of actions to refine physical beliefs and guide subsequent decisions across different physical systems. We demonstrate this capability using reconfigurable objects with more than 100 quadrillion possible loading arrangements in total, making configuration-specific training impractical. In robotic pushing, the framework achieved 97.1% success, compared with 50.0% for a separately tested geometric heuristic. When mass distribution and surface friction changed during manipulation, the robot adapted through interaction, reducing its median maximum motion-prediction error from 15.5 to 3.1 mm after load relocation while continuing towards its goal. The framework further enabled a robot to unfold a towel in just three flings by refining its physical belief, and to adapt its wiping strategy to an unfamiliar liquid, reducing the detected residue area by 99.68% after five physical passes. These findings suggest a route towards physical intelligence in which agents can act without complete knowledge of the world, continually refine their understanding through interaction, and apply that evolving knowledge across diverse physical systems through a shared reasoning mechanism.

## Introduction

Advances in multimodal artificial intelligence have enabled agents to interpret increasingly complex visual and linguistic information[1–3]. Yet understanding and acting in the physical world remains a fundamental challenge[4–6]. Physical interactions depend on properties that are often hidden from observation and vary across objects, materials and environments[7]. Two objects that appear identical may respond very differently to the same action[8]. For example, a push applied to two visually identical boxes can produce opposite rotations if their centres of mass lie on different sides of the applied force. An agent relying only on the current visual observation cannot distinguish these cases before acting. Effective physical intelligence therefore requires not only predicting how the world will respond, but also learning from those responses to guide subsequent actions.

Existing approaches have made substantial progress in robotic manipulation. End-to-end policies learn to map observations and instructions to actions[1,9], while general-purpose multimodal models provide powerful visual and semantic understanding[1]. Learned world models support planning by predicting the consequences of candidate actions[10–12], and physics-based methods use estimated physical properties[13,14] to optimize motion and control[15,16].

However, learned policies and predictive models can become unreliable when physical conditions differ from those encountered during training or assumed during modelling. Although system identification and online adaptation can reduce such discrepancies, estimating physical properties alone does not determine how an agent should use incomplete and changing physical knowledge to make its next decision. This raises a central question: how can an artificial agent develop physical intelligence that adapts to uncertain and changing conditions while remaining effective across different physical systems?

Human interaction with the physical world offers a perspective on this question. When handling an unfamiliar object, people use the consequences of their actions to revise their expectations and adjust subsequent movements[17–20]. An unexpected rotation, for example, may suggest an offset centre of mass or asymmetric friction without revealing which explanation is correct. Yet effective action can continue despite this ambiguity. What matters is not necessarily identifying the exact physical properties, but using the available evidence to decide what to do next. This suggests that physical intelligence may depend less on possessing complete physical knowledge than on the ability to continually refine and reason with that knowledge through interaction.

Here we show that this principle can support both adaptation to unfamiliar physics and manipulation across distinct physical systems. We introduce Interaction–Belief–Reasoning (IBR), a framework that connects the observed consequences of physical actions to belief refinement and subsequent action selection. Rather than requiring a complete physical model before acting, IBR uses interaction-derived evidence to update task-relevant physical beliefs and guide decisions under uncertainty. In robotic pushing, the framework achieves 97.1% success, compared with 50.0% for a geometric heuristic, and adapts when mass distribution and surface friction change during execution. We further demonstrate its application to the three tasks in Fig. 5: rigid-object grasping, towel unfolding and liquid manipulation, where physical feedback guides different forms of action refinement. These findings suggest a path towards physical intelligence in which agents acquire the knowledge needed for action through interaction and use that evolving knowledge to adapt across diverse physical systems (Supplementary Video 1).

# Results

## Interaction reveals latent physics for action

The physical response to an action depends on properties that are often hidden from observation. In the example in Fig. 1a, an object's visible shape and state provide information about its geometry and motion, but do not fully reveal latent properties such as mass distribution, inertia and contact friction. Consequently, two visually identical objects may respond differently to the same action, potentially rotating in opposite directions under an identical push. For a policy that selects actions solely from the current observation, the decision rule can be expressed as

$$a_t = f(o_t)$$

where $(o_t)$ denotes the observation at step $(t)$. Such a policy assigns the same action to identical observations, even when the underlying physical conditions demand different interventions. This illustrates a fundamental limitation of observation-based action selection: what an agent sees does not necessarily reveal how the physical world will respond.

Physical interaction provides a way to address this ambiguity. When an action produces an unexpected outcome, the observed response carries information about the hidden properties governing the system. An agent can use this evidence to revise its internal representation of the physical world, which we refer to as a physical belief. Unlike the current observation, physical belief incorporates information accumulated through previous interactions. Action selection can therefore be conditioned on both the observable state and the agent's evolving physical understanding:

$$a_t = f(o_t, b_t)$$

where $(b_t)$ denotes the physical belief at step $(t)$. As illustrated in Fig. 1b, the agent uses its physical prior and current belief to predict possible responses, selects an action according to the task objective and incorporates the observed consequence into subsequent decisions. The same observable configuration can consequently lead to different actions as the physical belief evolves.

A key challenge is that a single interaction rarely identifies the underlying physics uniquely. An unexpected rotation, for example, may result from an offset centre of mass, asymmetric friction or variations in contact conditions. Rather than committing to one explanation, the agent can retain multiple physical hypotheses consistent with the available evidence. Let $(B_t)$ denote this set of plausible hypotheses. After executing an action, the agent compares the observed response with the responses predicted under the current hypotheses and updates the belief as

$$B_{(t+1)} = B_t \cap C_{(t+1)}$$

where $C_{t+1}$ contains the hypotheses whose predicted responses agree with the new observation within measurement tolerance (Supplementary Methods 1). Figure 1c illustrates this update over an action sequence from $B_t$ to $B_n$: the observed trajectory excludes explanation *B*, whereas *A* and *C* remain compatible. The remaining hypotheses determine the range of responses the agent predicts for each candidate action.

Importantly, the value of physical belief extends beyond identifying hidden properties: it makes incomplete physical knowledge actionable. Using the physical prior, the agent evaluates the predicted consequences of candidate actions under its updated belief. For a task-dependent cost $(J)$ and a set of admissible actions $(\mathcal{A})$, the decision can be expressed as

$$a_{(t+1)} \in \operatorname{argmin}_{(a \in A)} J\left(a, B_{(t+1)}\right) \ .$$

Here, the cost depends on the physical responses predicted under the current belief, while the admissible action set incorporates relevant physical and operational constraints. Figure 1c illustrates how the updated belief guides the evaluation and selection of the next action. Two candidate pushes, for example, may move an object the same distance towards a target but rotate it by different amounts. If the task limits rotation, the agent can use the predicted angles to choose between them.

The resulting process connects physical understanding and action in a continuous loop: actions generate observations, observations refine physical beliefs, and the updated beliefs guide subsequent actions. Fig. 1d illustrates how this principle applies both when an agent encounters an unfamiliar physical configuration and when previously acquired physical knowledge becomes unreliable as conditions change. It establishes a basis for physical intelligence in which the agent can act under uncertainty while continually revising its understanding of the physical world.

## Physical belief links interaction to action reasoning

Physical belief provides a representation of hidden physical properties, but its value for intelligent action depends on how this knowledge is incorporated into subsequent decisions. We establish this connection through Interaction–Belief–Reasoning (IBR), which links belief updating and action reasoning within the closed loop illustrated in Fig. 2a. Following an action, the agent compares the observed physical response with predictions derived from its current belief and physical prior. Discrepancies between prediction and observation provide evidence for revising the belief. The updated belief then informs the evaluation of candidate actions under task objectives and physical constraints, allowing the agent to adapt its decisions as its physical understanding evolves.

This process is not restricted to a particular physical model or manipulation strategy. Each task supplies its own physical knowledge, belief representation and available actions, while retaining the same interaction–belief–reasoning process. In pushing, observed motion and contact forces update effective physical parameters, which inform contact-point proposals by a vision–language model and force optimization through model predictive control. In grasping, an updated estimate of the centre-of-mass offset informs whether to continue manipulating the object or regrasp it. In towel unfolding, the agent uses observed deformations to refine its estimates of the towel’s physical parameters and obtains the optimal unfolding motion computed from these estimates. In liquid manipulation, the observed response to scraping informs the selection of subsequent contact operations, including switching to absorption. Thus, physical knowledge and action choices can differ substantially across systems, while the same reasoning process connects interaction-derived evidence to subsequent decisions.

We first examined how belief refinement influences action selection in a controlled two-parameter simulation (Supplementary Methods 1). After each push, the agent retained physical hypotheses whose predicted responses agreed with the observation within measurement tolerance. As shown in Fig. 2b, three of the six observations further constrained the compatible parameter region, while the parameters used to generate the simulated motion remained within that region. This refinement narrowed the range of predicted motions. The agent used these predictions to assess how contact location and impulse affected translation and rotation for each candidate push.

We compared paired pushes generated from the initial and updated beliefs in Fig. 2b. Among the candidate pushes in Fig. 2c evaluated under the final physical belief, the fraction satisfying the hardware and task constraints while achieving a control cost within 10.6% of the known-parameter optimum increased from 11.8% for proposals generated with the initial belief to 68.6% for those generated with the updated belief. The remaining compatible models also produced more consistent motion predictions, reducing the prediction range in Fig. 2d to 18.8% of its initial width. In this simulation, the observed responses narrowed the range of predicted motion and helped the agent propose more pushes that met the same task constraints at a cost close to the known-parameter optimum.

## Interaction-refined physical beliefs enable manipulation under unseen physics

We investigated whether interaction-refined physical beliefs could support manipulation under unfamiliar physical conditions. In planar pushing, the appropriate contact point and applied force depend on an object's mass, centre of mass and surface friction, which may be unknown before interaction. We deployed IBR on the robotic pushing platform shown in Fig. 3a and Supplementary Video 2 to examine how physical beliefs inform subsequent actions.

We first examined how interaction improved physical predictions. Starting from five different centre-of-mass (CoM) estimates, the agent updated its belief using the same recorded pushing observations. The estimates in Fig. 3b progressively approached a common region, while the mean three-second endpoint prediction RMSE in Fig. 3c decreased from 56.2 to 3.4 mm after three pushes. In Fig. 3d, the mean change between successive CoM estimates also decreased from 37.0 mm after the first push to 5.2 mm after the tenth. Thus, a short interaction history substantially improved motion prediction and reduced sensitivity to the initial physical estimate.

We next examined whether this knowledge influenced action reasoning. In the simulations in Fig. 3e, supplying correct CoM information to the vision–language model yielded 98.9% contact-inference accuracy, compared with 61.5% with no physical prompt and 44.0% with incorrect CoM information. As Fig. 3h illustrates, different CoM hypotheses also produced different contact distributions and predicted trajectories under otherwise identical conditions. These results show that physical knowledge directly influences the actions considered by the agent.

We then evaluated its contribution to real-world manipulation. The full framework achieved 97.1% pushing success, compared with 79.4%, 90.9% and 55.9% when the belief updater, the VLM contact proposer or MPC was removed, respectively. Among the successful trials in Fig. 3f, the median number of pushes increased from five for the full framework to six, eight and seven in the corresponding ablations. The geometric heuristic evaluated separately in Fig. 3g achieved 50.0% success. These comparisons support the complementary roles of belief updating, contact reasoning and force optimization.

Finally, IBR achieved 91.1% success in the tests in Fig. 3i across tested combinations of mass, load placement and friction, and 95.6% across the different initial positions in Fig. 3j. Physical conditions remained fixed within each trial. Together, these findings demonstrate how interaction-derived physical knowledge improves prediction and action selection, enabling reliable manipulation across unfamiliar physical configurations without configuration-specific policy training. We next examined whether this adaptability persists when the underlying physics changes during execution.

## Physical belief supports manipulation under changing physics

Physical properties may change during manipulation, making previously acquired knowledge unreliable. We investigated whether IBR could adapt to such changes while maintaining goal-directed action. The reconfigurable objects shown in Fig. 4a accommodated up to $3^{36}$ nominal loading arrangements per object, making configuration-specific training impractical. Using a K-shaped object, we introduced successive changes in mass, mass distribution and surface friction: additional weight was inserted, the robot pushed the object onto a higher-friction surface, and the load was subsequently relocated to the opposite side (Supplementary Video 3). These changes altered the object's physical response despite its unchanged visible geometry.

In the trajectory shown in Fig. 4b, the robot continued making progress towards the target as the object entered the higher-friction region and resumed target-directed pushing after each manual reconfiguration. As new physical responses became available, the planning model’s estimate of the effective centre shifted, as Fig. 4c shows. The planar contact force measurements in Fig. 4d increased after adding weight and increased further on the higher-friction surface, reflecting the changing mechanical demands of manipulation. Together, these observations show how the physical information available to the robot evolved as the underlying conditions changed.

We next examined whether interaction could restore predictive accuracy when previously acquired physical estimates became outdated. Three-second motion predictions reconstructed from recorded contact forces and trajectories showed the temporary increases in error seen in Fig. 4e following physical reconfiguration, followed by improvement with subsequent observations. After load relocation, the median maximum planar prediction error decreased from 15.5 to 3.1 mm, an approximately 80% reduction. This recovery indicates that interaction-refined physical beliefs became increasingly consistent with the object's changed response.

Crucially, these updates informed subsequent action decisions. During the execution shown in Fig. 4f, the vision–language model proposed contact locations and model predictive control optimized the applied forces, while observed responses between pushes were used to revise the physical belief. The updated estimates then informed subsequent contact reasoning and force optimization. These results show that physical knowledge need not remain fixed during manipulation: when the underlying conditions change, an agent can revise its physical belief through interaction and use that evolving knowledge to continue goal-directed action.

## Unified belief-grounded reasoning across physical systems

Physical reasoning becomes more challenging when different systems require fundamentally different knowledge and actions. The properties governing rigid-object motion, soft-material deformation and liquid behaviour cannot be described by a single task-specific model. Yet effective manipulation in each case requires the agent to interpret the consequences of its actions, revise its physical understanding and decide what to do next. We therefore examined whether the interaction–belief–reasoning process established in pushing could extend to rigid-object grasping, towel unfolding and liquid manipulation. These tasks differ not only in their physical properties, but also in how physical knowledge informs action: determining when to regrasp, optimizing a fling trajectory or switching between contact operations.

In rigid-object grasping, an unknown centre of mass introduces uncertainty about the torques a grasp must withstand during motion. In the grasping trial in Fig. 5a, the robot initially assumed that the centre of mass coincided with the geometric centre, then revised this estimate using the observed responses during lifting, transfer and rotation. As the estimated centre shifted towards the upper part of the object, the robot reassessed whether the current grasp could support the remaining motion. At the regrasp request, the initial grasp had reached 56.6% of the reference pose-path length. With IBR, the robot completed 100% of the reference trajectory after regrasping and successfully placed the object (Supplementary Video 4). Without IBR, the object fell during rotation at a pose corresponding to 62.9% of the same trajectory (Supplementary Methods 10). The experiment illustrates how an evolving physical belief can trigger a change in grasping strategy rather than merely adjust a continuous control parameter.

For deformable objects, the relevant uncertainty concerns material dynamics rather than mass distribution alone. In the towel-unfolding sequence in Fig. 5b, the robot began with candidate models spanning six material parameters, including bending stiffness and damping, and compared observed deformations with simulated outcomes after successive flings. The agent used the updated estimates of the towel’s physical parameters to optimize each subsequent fling for maximum predicted coverage. After two updates, approximately 96% of the sampled parameter combinations had been excluded, and the absolute difference between predicted and measured towel area had decreased by 62.8%. Projected area rose from 37.5% of the sequence maximum after the first fling to 100% after the third. The third fling was the first to reach the stopping threshold of 90% of the towel’s nominal area (Supplementary Video 5). The same approach also generalized to unfolding a previously unseen towel on a surface with different friction (Supplementary Methods 10).

The same reasoning process guided the selection of contact operations in liquid transfer. In Fig. 5c, the first scrape lowered the estimated viscosity score from 9.3 to 1.0, meaning the agent inferred from the liquid’s response that it flowed more readily than initially expected. The agent then switched to absorption with the same sponge. The score remained low after the first absorption pass (1.0274), and the remaining stain geometry guided subsequent sponge placements. The detected area decreased by 27.3% after the initial scraping pass and by 99.68% after five physical passes. No stain regions were detected after the sixth pass, satisfying the stopping criterion (Supplementary Video 6). As in pushing and towel unfolding, the agent used its updated physical belief to select a more suitable way to transfer the unfamiliar liquid. This belief-guided approach also generalized to liquids of different viscosities (Supplementary Methods 10).

These experiments reveal a common principle across distinct physical systems. In pushing, physical belief informs contact selection and force optimization; in grasping, it determines whether to maintain or revise a grasp; in towel unfolding, it guides the optimization of the fling trajectory; and in liquid manipulation, it informs the choice and placement of contact operations. Although the physical models, belief representations and action-evaluation procedures differ, each system uses the consequences of actions to revise task-relevant physical knowledge and guide subsequent decisions. The commonality therefore lies not in a universal physical model or manipulation policy, but in a shared reasoning process that turns evolving physical knowledge into goal-directed action across different systems.

## Discussion

Our findings suggest that effective physical intelligence does not require complete or permanently accurate knowledge of the physical world. Instead, an agent can act with incomplete physical knowledge, use the consequences of its actions to refine that knowledge and adapt subsequent decisions accordingly. This relationship between action and physical understanding is particularly important when relevant properties are hidden from observation or change during manipulation. Rather than treating physical uncertainty solely as an obstacle to be resolved before acting, the framework allows physical knowledge to evolve alongside task execution.

A central contribution of this work is that this process extends across different physical systems without requiring a universal physical model or a common manipulation policy. Rigid-object pushing and grasping, deformable-object unfolding and liquid manipulation involve distinct physical properties and decision spaces. Nevertheless, each task connects observed physical responses to a task-relevant belief and uses that belief to guide subsequent actions. Physical belief may take the form of estimated dynamic parameters, a set of plausible material models or a response-derived physical score. The unifying principle is therefore not the representation itself, but the ability to transform evolving physical knowledge into decisions through a shared interaction–belief–reasoning process.

This perspective complements existing approaches to robotic intelligence. Data-driven policies can acquire useful manipulation behaviours from demonstrations or experience, while predictive models and system identification provide ways to represent physical dynamics. Belief-grounded reasoning offers a complementary connection between physical understanding and action: rather than relying exclusively on a fixed learned policy or requiring a uniquely identified physical model, the agent can revise task-relevant physical estimates from observed outcomes and use them to evaluate subsequent decisions. The resulting framework separates the shared reasoning process from the physical models, objectives and constraints required by individual tasks, providing a basis for adaptation across unfamiliar and changing conditions.

In each demonstration, the agent used a task-specific physical prior and the observed response to its previous action to compare a defined set of candidate actions. Future work could explore how agents use richer representations of physical belief to interpret ambiguous or noisy observations and coordinate multiple manipulation skills in complex environments. More broadly, our results point towards physical intelligence as a continuing process of acting, learning from physical consequences and reasoning with incomplete knowledge, rather than relying on a complete description of the world before action begins.

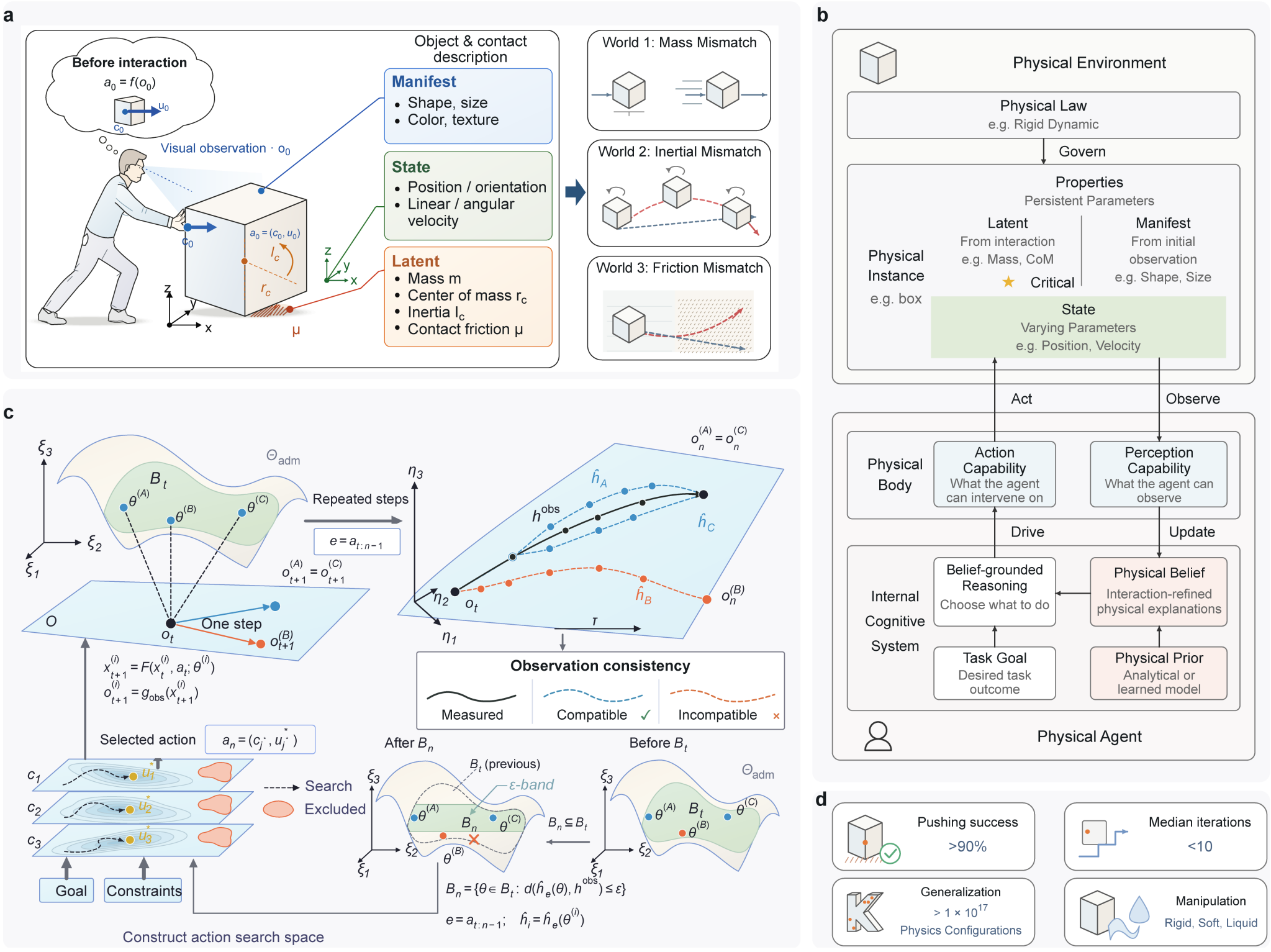

**Figure 1 | Physical intelligence through interaction and belief-grounded reasoning.** **a**, Observable and latent physical properties during manipulation. An object's visible geometry and motion do not fully reveal its mass distribution, inertia or contact friction, and visually identical objects may respond differently to the same action. **b**, Interaction between the physical agent and its environment. The agent maintains a physical belief that integrates prior knowledge with observed physical responses and uses this evolving belief to guide subsequent actions. **c**, Geometric interpretation of physical belief refinement and action reasoning. Observed responses constrain the set of plausible physical explanations, excluding hypotheses inconsistent with the evidence while retaining compatible alternatives. The updated belief guides the evaluation of candidate actions under task objectives and physical constraints, enabling decisions without complete identification of the underlying physics. **d**, Representative manipulation scenarios illustrating belief-grounded reasoning under unfamiliar and changing physical conditions.

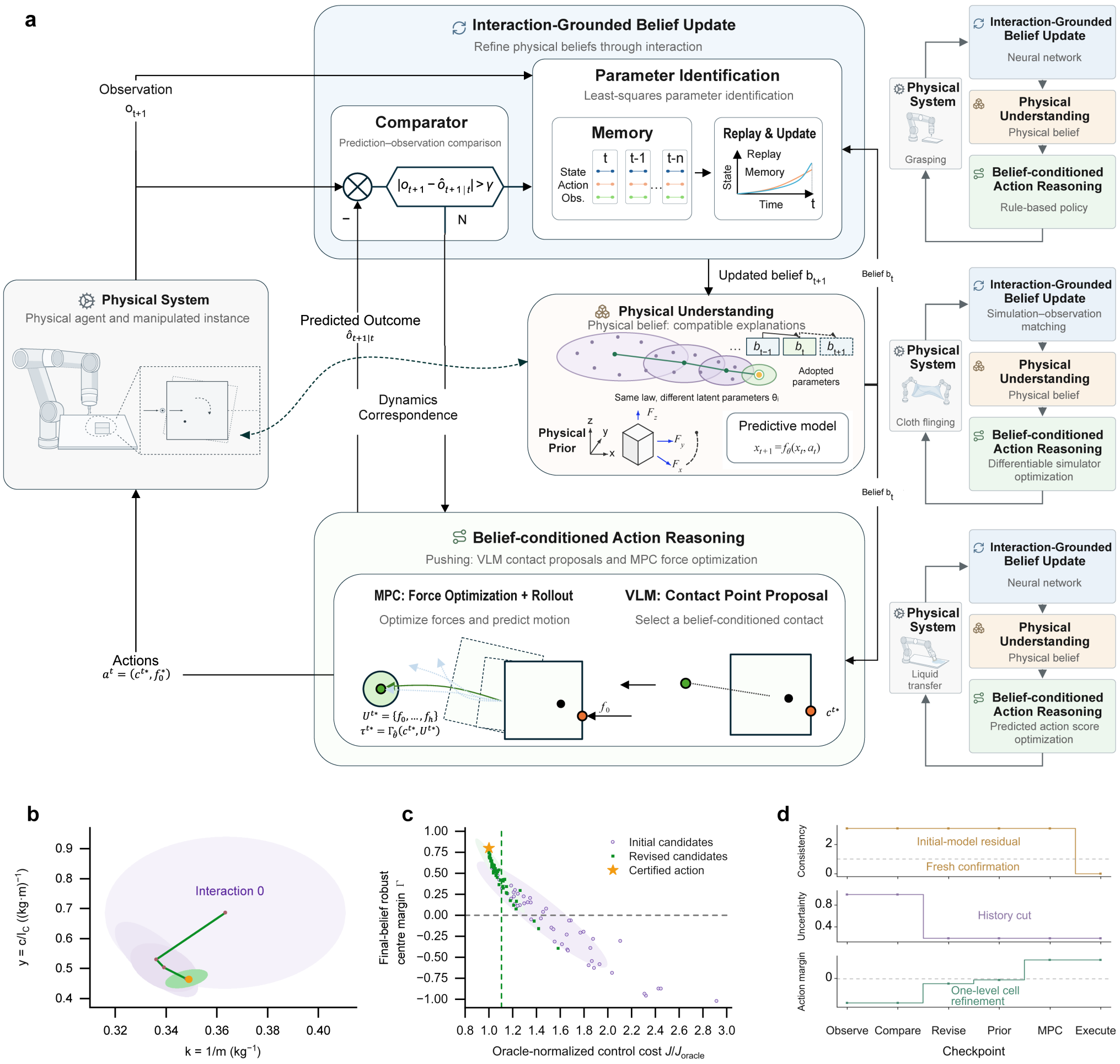

**Figure 2 | Interaction-grounded belief refinement and belief-conditioned action reasoning.** **a**, The Interaction–Belief–Reasoning (IBR) framework and its implementation across four manipulation tasks. Observed physical responses are compared with model predictions to update physical beliefs, which subsequently guide action selection and optimization under task-specific objectives and constraints. **b**, Physical belief refinement in a two-parameter simulation. Ellipses summarize the spread and orientation of successive belief regions. The green line connects their centroids, starting from the initial belief centroid (Interaction 0). The orange dot marks the true physical parameters used in the simulation. **c**, Belief-conditioned action evaluation. All candidate pushes generated from the initial and updated beliefs in b are shown. Cost is normalized to the optimum under known physical parameters. Robustness margins are evaluated under the final belief. **d**, Model-consistency and task diagnostics during belief refinement and action reasoning. Orange, normalized discrepancy between observed and predicted physical responses. Purple, task-related prediction uncertainty relative to its initial value. Green, worst-case task margin of the best available action or action cell. Dashed lines indicate the model-consistency threshold and zero action margin.

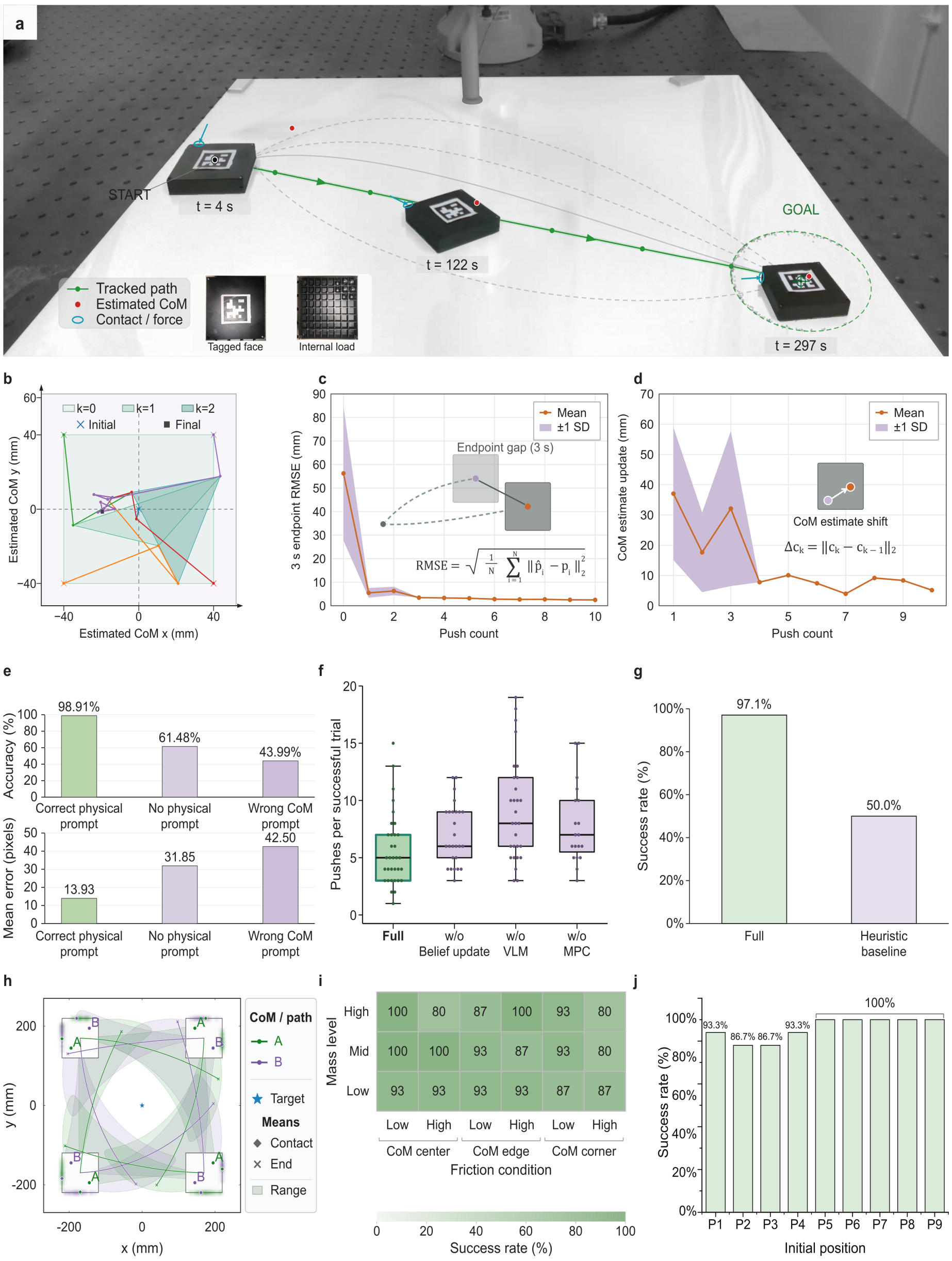

**Figure 3 | Interaction-refined physical beliefs enable robotic pushing under unfamiliar physical conditions.** **a**, AprilTag-tracked block path (green), estimated centre-of-mass (CoM) positions, contact points, commanded force directions and target-reaching positions. Path arrows indicate motion direction. Long grey arcs are schematic start-to-goal guides. Short grey segments show MPC references. The final photograph is positioned schematically. Insets show the block and its internal loading slots. **b**, Evolution of CoM estimates from five different initializations based on the same ten recorded pushes. Shading encloses the estimates after k pushes (darker teal triangle, k = 2). From push 3 onwards, the five paths overlap at this scale. **c**, Root-mean-square error (RMSE) of three-second endpoint predictions. **d**, Mean change between successive CoM estimates across five initializations (shading, ±1 sample standard deviation). **e**, Vision–language model (VLM) contact-inference accuracy and localization error with correct, absent or incorrect physical information. **f**, Ablation analysis of online parameter identification, VLM contact reasoning and model predictive control (MPC). Box plots show force-confirmed push counts among successful trials. **g**, Pushing success rates for the full framework and a separately evaluated geometric heuristic. **h**, Contact proposals and predicted trajectories under different CoM hypotheses. Colours distinguish CoM hypotheses. Symbols indicate the target, mean contact positions and mean trajectory endpoints. Shaded regions are smoothed for display. **i**, Pushing success rates across mass, load-placement and friction conditions. **j**, Success rates across initial object positions.

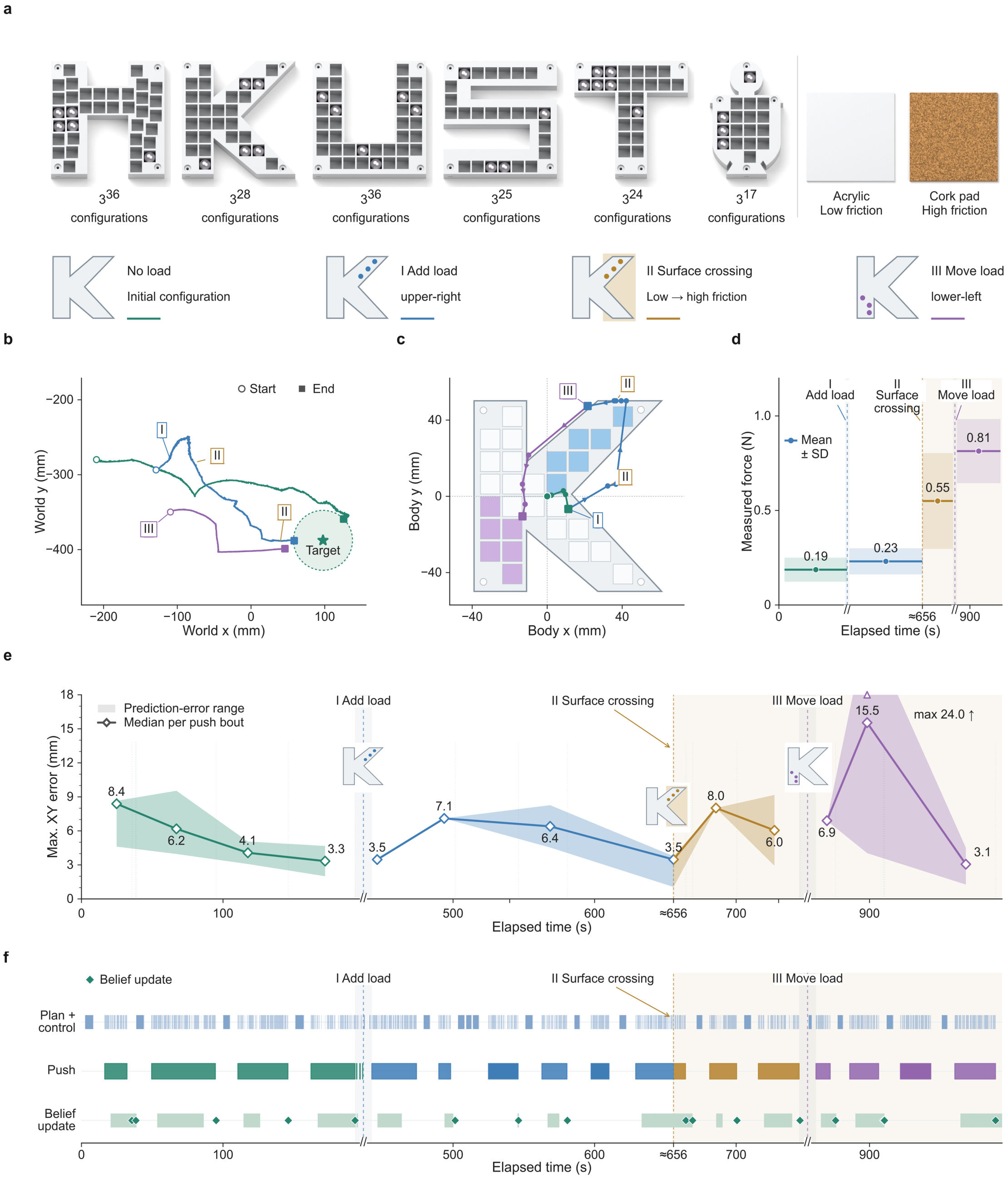

**Figure 4 | Interaction-grounded adaptation to changing physical conditions.** **a,** Reconfigurable objects and experimental stages showing different weight arrangements, contact surfaces and successive changes in mass, mass distribution and friction. **b**, Object trajectories relative to the target during pushing across changing physical conditions, including phases following manual reconfiguration. **c**, Evolution of the estimated effective centre. Blue slots show where the steel balls were added (I), and purple slots show where they were moved (III). **d**, Mean planar contact force magnitude at each stage. Shaded bands indicate ±1 sample standard deviation. **e**, Retrospective evaluation of three-second motion-prediction errors using recorded contact forces and trajectories. Diamonds indicate the median of the sample-wise maximum planar errors within each pushing bout; shading shows their range. Following load relocation, the median error decreased from 15.5 to 3.1 mm. **f**, Timeline of action execution and physical belief updates. Wide and narrow blue intervals indicate VLM requests and MPC solves, respectively. Solid bars denote pushing bouts, pale green windows group model updates, and diamonds mark parameter changes. The time axis in d–f compresses the two pauses for manual load adjustment (I and III). Pushing continued across the surface boundary (II).

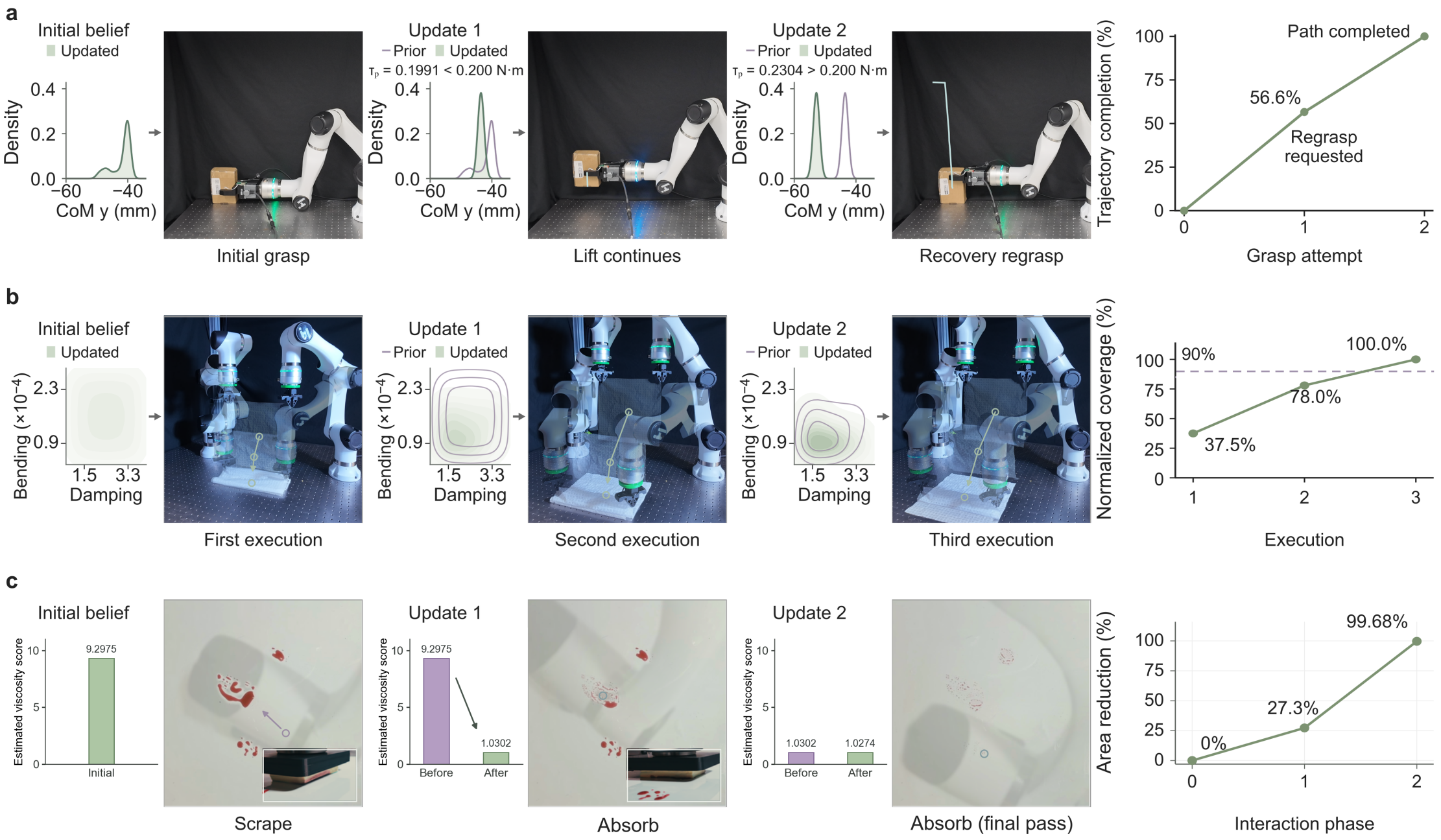

**Figure 5 | Unified belief-grounded reasoning across distinct physical systems.** **a**, Rigid-object grasping with an unknown centre of mass (CoM). Density curves show pre-recovery CoM estimates along the y axis of the initial grasp frame. $\tau_p$ is the predicted upper bound on peak torque over the remaining motion. Trajectory completion accounts for both translation and rotation along the reference path. The photographs show the initial grasp, continued lift and regrasp. **b**, Towel unfolding through material belief refinement. Contours show the initial and updated material parameter sets projected onto damping and bending parameters. Circles and arrows trace the towel-silhouette centre. The plot shows projected area as a percentage of the maximum measured in this sequence. The dashed line marks 90% of that maximum. **c**, Liquid manipulation with unknown viscosity. Arrows indicate planned scraping directions and circles mark absorption sites. The plot shows the reduction in detected stain area relative to its initial value. The absorption curve ends at the last quantified observation.

# References

1. Wang, X. et al. Multimodal learning with next-token prediction for large multimodal models. *Nature* **650**, 327–333 (2026).

2. Mon-Williams, R., Li, G., Long, R., Du, W. & Lucas, C. G. Embodied large language models enable robots to complete complex tasks in unpredictable environments. *Nat. Mach. Intell.* **7**, 592–601 (2025).

3. Barreiros, J. et al. A careful examination of large behavior models for multitask dexterous manipulation. *Sci. Robot.* **11**, eaea6201 (2026).

4. Piloto, L. S., Weinstein, A., Battaglia, P. & Botvinick, M. Intuitive physics learning in a deep-learning model inspired by developmental psychology. *Nat. Hum. Behav.* **6**, 1257–1267 (2022).

5. Billard, A. & Kragic, D. Trends and challenges in robot manipulation. *Science* **364**, eaat8414 (2019).

6. Xue, C. et al. Phy-Q as a measure for physical reasoning intelligence. *Nat. Mach. Intell.* **5**, 83–93 (2023).

7. Marneweck, M. & Grafton, S. T. Neural substrates of anticipatory motor adaptation for object lifting. *Sci. Rep.* **10**, 10430 (2020).

8. Fazeli, N. et al. See, feel, act: Hierarchical learning for complex manipulation skills with multisensory fusion. *Sci. Robot.* **4**, eaav3123 (2019).

9. Kim, J. W. B. et al. SRT-H: A hierarchical framework for autonomous surgery via language-conditioned imitation learning. *Sci. Robot.* **10**, eadt5254 (2025).

10. Hafner, D., Pasukonis, J., Ba, J. & Lillicrap, T. Mastering diverse control tasks through world models. *Nature* **640**, 647–653 (2025).

11. Jensen, K. T., Hennequin, G. & Mattar, M. G. A recurrent network model of planning explains hippocampal replay and human behavior. *Nat. Neurosci.* **27**, 1340–1348 (2024).

12. Medany, M., Piglia, L., Achenbach, L., Mukkavilli, S. K. & Ahmed, D. Model-based reinforcement learning for ultrasound-driven autonomous microrobots. *Nat. Mach. Intell.* **7**, 1076–1090 (2025).

13. Kaufmann, E. et al. Champion-level drone racing using deep reinforcement learning. *Nature* **620**, 982–987 (2023).

14. Yin, H., Varava, A. & Kragic, D. Modeling, learning, perception, and control methods for deformable object manipulation. *Sci. Robot.* **6**, eabd8803 (2021).

15. Song, Y., Romero, A., Müller, M., Koltun, V. & Scaramuzza, D. Reaching the limit in autonomous racing: Optimal control versus reinforcement learning. *Sci. Robot.* **8**, eadg1462 (2023).

16. Foehn, P., Romero, A. & Scaramuzza, D. Time-optimal planning for quadrotor waypoint flight. *Sci. Robot.* **6**, eabh1221 (2021).

17. Johansson, R. S. & Flanagan, J. R. Coding and use of tactile signals from the fingertips in object manipulation tasks. *Nat. Rev. Neurosci.* **10**, 345–359 (2009).

18. Flanagan, J. R. & Beltzner, M. A. Independence of perceptual and sensorimotor predictions in the size–weight illusion. *Nat. Neurosci.* **3**, 737–741 (2000).

19. Wolpert, D. M., Diedrichsen, J. & Flanagan, J. R. Principles of sensorimotor learning. *Nat. Rev. Neurosci.* **12**, 739–751 (2011).

20. Heald, J. B., Ingram, J. N., Flanagan, J. R. & Wolpert, D. M. Multiple motor memories are learned to control different points on a tool. *Nat. Hum. Behav.* **2**, 300–311 (2018).

# Methods

## Updating physical belief through interaction

Before a push, let $z = (x_0, \theta)$ denote one hypothesis about the block. Here $x_0$ is its initial motion state and $\theta$ contains its physical parameters, including mass and centre of mass. Let $\pi(z)$ be the initial observation predicted by that hypothesis. For an observed image $o$, the observation fibre is the set of hypotheses that give that image. For example, a block at rest with its load on the left and the same block with its load on the right can have the same visible pose and outline. Both hypotheses then belong to the same fibre.

$$\mathcal{F}_o = \{z : \pi(z) = o\}.$$

After $t$ interactions, the evidence is the history $h_t$ of observations and executed actions. For a fixed physical configuration, let $\Pi_t(z)$ be the histories the model permits under hypothesis $z$, allowing for measurement error. The set $S(h_t)$ contains precisely the initial hypotheses compatible with the recorded history. Propagating those hypotheses through the dynamics model to the current step gives the joint set of possible current states and physical parameters, a set-valued representation of physical belief.

$$S(h_t) = \{z : h_t \in \Pi_t(z)\}.$$

It follows that $S(h_{t+1}) \subseteq S(h_t)$. Every hypothesis compatible with the extended history must explain both the earlier observations and the response to the new action. Suppose the two load placements predict different turns for the same push. If the measured turn falls within the range allowed by only one hypothesis, only that hypothesis survives among the two. If both ranges contain the observation, both remain. Supplementary Methods 1 gives the formal conditions.

For system $i$ at decision step $t$, executing $a_t$ yields observation $o_{t+1}$. The current physical belief $b_t^{(i)}$ is updated to $b_{t+1}^{(i)}$ according to

$$b_{t+1}^{(i)} = \mathcal{U}_i(b_t^{(i)}, a_t, o_{t+1}; \mathcal{P}_i),$$

where $\mathcal{U}_i$ is the task’s update rule and $\mathcal{P}_i$ its physical prior. In pushing, the agent represents its physical belief by a point estimate of effective dynamics parameters. The estimate is judged by its ability to predict subsequent motion.

The agent records the planar pose, contact location and in-plane force for each push. AprilTag tracking provides block pose, and RGB-D CAD registration localises letter-shaped objects. Tool geometry determines the contact point, and a rod-tip sensor measures the contact reaction (Supplementary Methods 2 and 7).

In the pushing task, the physical belief is a point estimate of the six effective model parameters $\theta = (m, \mu, c_x, c_\gamma, \rho, b)$, defined in Supplementary Methods 4. To test a candidate $\theta$ against a recorded segment $j$, the agent starts from the measured pose and velocity $s_j$ and replays the measured forces at their recorded contact locations. Denote this input history by $u_j$. The planar dynamics model $F$ predicts the endpoint pose $\hat{y}_j$ (position and yaw) for that same push.

$$\hat{y}_j(\theta) = F_\theta(s_j, u_j).$$

Comparing these predictions with the measured endpoints gives scaled position and yaw errors. Write $r_i(\theta)$ for one such error, with $i$ indexing the errors across recorded segments. The agent fits a parameter vector $\theta_{\text{fit}}$ within the physical bounds $\Theta$ by minimising their total penalty. The robust penalty $\rho$ limits the influence of unusually large errors.

$$\theta_{\text{fit}} \in \underset{\theta \in \Theta}{\arg\min} \sum_i \rho(r_i(\theta)).$$

This fit implements the belief update described above. On a subsequent push, the agent checks the maximum Euclidean position error and the maximum absolute wrapped yaw error over a fixed time window. Adoption also requires the comparisons with the current estimate described in Supplementary Methods 6. The estimated centre of mass then guides the next contact proposal, and the full estimate predicts the effects of candidate forces (Supplementary Methods 4 and 6).

During grasping, the agent estimates the centre-of-mass offset from fingertip forces, gripper motion and commands and takes the componentwise median of recent estimates. After a towel fling, it retains the material models whose replayed shapes best match the observed area, outline and height. For liquid transfer, it updates a response score from images before and after each pass, the executed action and its prior score (Supplementary Methods 10).

## Action search guided by physical belief

Given the physical belief, predictive model $F_i$, goal $g_i$ and constraints $\mathcal{C}_i$, the search rule $\mathscr{R}$ selects the nominal action $a_t^*$ according to

$$a_t^* = \mathscr{R}(b_t^{(i)}, F_i, g_i, \mathcal{C}_i).$$

For pushing, the deployed vision–language model (VLM) uses the observed image, boundary and pose (o), the goal (g) and the current physical estimate ($\hat{\theta}$), including the estimated centre of mass, to select a boundary contact c. At that contact, model predictive control (MPC) uses the measured state x and the same estimate to optimise the inward force sequence u.

$$c = \mathrm{VLM}(o, g, \hat{\theta}), \quad u^* \in \underset{u \in U(c)}{\arg\min} J(u \mid c, x, g, \hat{\theta}).$$

Here J is the task cost for a force sequence at the given contact point. Supplementary Methods 4 describes the search and ranking rules. Supplementary Methods 3 and 7 describe contact selection and verification.

Before approaching, complete force-sensor zeroing. Apply only the first force of the selected sequence and replan from each new measured state while keeping the parameter version fixed for that contact. If the observation expires or the contact check fails, hold execution until the required observation or contact is refreshed. Record the measured force and motion for the next fit. Contact execution and recovery are described in Supplementary Methods 4, 5 and 7.

Use measured positions to evaluate execution. For the block configuration test in Fig. 3i, record the time of first entry into the goal region (Supplementary Methods 8). To reconstruct the dynamic K trajectory, separate pushing bouts at the two manual load adjustments and leave gaps for manual displacement. For letter pushing, use the measured path and distance to the assigned target to assess progress (Supplementary Methods 9).

During grasping, the agent uses the estimated centre-of-mass offset to predict peak torque over the remaining motion. If the predicted bound exceeds the limit for the confirmation interval, it selects the feasible grasp with the lowest bound. For towel unfolding, the agent uses the updated physical parameter estimates to compute and execute the feasible fling trajectory with the highest predicted coverage. For liquid transfer, the updated response score and stain geometry guide the choice between scraping and absorption (Supplementary Methods 10).

## Statistics

In the action-selection simulation, we generated 51 candidate pushes from the initial physical belief and 51 from the updated belief. We compared the percentages of candidates meeting the same hardware, task and cost criteria.

To evaluate physical belief update in block pushing, we fitted the dynamics model to the same ten recorded pushes using five initial centre-of-mass estimates. We computed the root-mean-square error of the predicted block position 3 s ahead over 146 prediction windows from ten pushes. We report the mean and sample standard deviation across initialisations for both prediction RMSE and changes in estimated centre-of-mass position.

We compared VLM contact accuracy across three prompt conditions on the same 366 simulated tasks. In the block-pushing experiments, we calculated success rates separately for each experimental group. We summarised recorded push counts in successful trials using medians and interquartile ranges.

In a K-shaped object trial with changing mass distribution and friction, we calculated the mean and sample standard deviation of contact force magnitudes at each stage. The measured-force replay in Fig. 4e yielded 35 maximum planar prediction errors across 13 pushing bouts. We report the median and range for each bout.

For grasping, towel unfolding and liquid transfer, we quantified task progress using reference trajectory completion, relative projected towel area and the percentage reduction in detected stain area, respectively. Supplementary Methods 1 and 8–10 provide sample sizes and detailed calculation procedures.

## Data availability

The paper reproduction repository for experimental data, figure-source data and associated experimental records is https://github.com/Soil-L/Physical-intelligence-through-interaction-and-unified-belief-grounded-reasoning.

## Code availability

The paper reproduction repository for the study code, configuration files and reproduction instructions is https://github.com/Soil-L/Physical-intelligence-through-interaction-and-unified-belief-grounded-reasoning.

## Author contributions

Zhengrong Ling developed the theoretical derivations, designed the framework, developed the system, conducted the experiments, analysed the data and wrote the manuscript. Jinzhao Yang contributed through extensive discussions of the framework and the physical belief update process. Tsz Ki Gao helped develop the vision–language model component and implemented and tested the grasping experiments. Tianci Yin contributed through extensive discussions of the framework design. Zhenghao Huang implemented and tested the towel unfolding system. Jingwen Liao and Yanjing Xiao implemented and tested the liquid transfer system. Yifeng Tang, Hao Ren, Ruijia Zhang and Baihui You contributed to discussions of the ideas underlying the study and helped write the manuscript draft. Yajing Shen led and supervised the project and served as the corresponding author.

## Competing interests

The authors declare no competing interests.